\documentclass[a4paper,conference]{IEEEtran}
\IEEEoverridecommandlockouts

\usepackage{graphicx}
\usepackage{booktabs}
\usepackage{multirow}
\usepackage{amsmath,amssymb}
\usepackage{cite}
\usepackage{url}
\usepackage{pifont}
\usepackage{array}
\usepackage{tabularx}
\usepackage{microtype}
\usepackage{xspace}
\usepackage[backref=false,pagebackref=false,colorlinks=true,citecolor=blue,linkcolor=blue,urlcolor=blue]{hyperref}

\newcommand{\cmark}{\ding{51}}
\newcommand{\xmark}{\ding{55}}
\newcommand{\method}{FARGrasp\xspace}
\newcommand{\executor}{ICPE\xspace}
\newcommand{\accCurrentOnly}{91.8}
\newcommand{\accShuffled}{76.4}
\newcommand{\accMatched}{98.7}

\title{Future-Action-Aware Grasp Intent Reasoning for Multi-Step Service Robot Manipulation}

\author{
    Xiaodong Li,
    Guohui Tian, \emph{Member, IEEE},
    Yongcheng Cui,
    and Xuyang Shao
    \thanks{This work was supported by the National Natural Science Foundation of China under Grant 62273203, the National Key R\&D Program of China under Grant 2018YFB1307101, and the Taishan Scholars Program of Shandong Province (ts201511005). \textit{(Corresponding author: Guohui Tian.)}}%
    \thanks{Xiaodong Li, Guohui Tian, and Xuyang Shao are with the School of Control Science and Engineering, Shandong University, Jinan 250061, China (e-mail: lixd@mail.sdu.edu.cn; g.h.tian@sdu.edu.cn).}%
    \thanks{Yongcheng Cui is with the School of Mathematics and Statistics, Shandong Normal University, Jinan 250014, China.}
}

\begin{document}
\maketitle

\begin{abstract}
Multi-step service robot manipulation requires a grasp to support not only initial pickup but also the interaction that immediately follows. A physically stable grasp can still fail downstream if it occupies a functional region needed next. We study the action immediately following a pickup in a planned sequence as a local temporal condition for grasp-intent reasoning. We propose \method, which maps a high-level instruction to an ordered action sequence, pairs each pickup with its immediate successor, and fuses this local action context with the RGB observation in a CLIP-based multimodal reasoner to predict a discrete grasp intent. Rather than acting as a direct grasp label, the successor supplies task-transition context that constrains how the object should be grasped. The predicted intent then conditions a fixed point-cloud-based 6-DoF Intent-Conditioned Pose Executor (\executor) for downstream grasp pose synthesis. LoRA adaptation raises LLaMA3-8B task success rate on ALFRED from 12.77\% to 35.26\% and subgoal success rate on WAH-NL from 20.53\% to 24.30\%. On our InstructPart-derived 68-class grasp-intent dataset, conditioning on the matched successor achieves \accMatched\% accuracy, outperforming the current-action-only variant (\accCurrentOnly\%), the shuffled-successor variant (\accShuffled\%), and a zero-shot CLIP baseline (60.2\%). Simulator execution traces, 3DAP pose evaluations, and real-robot demonstrations further confirm that immediate-successor context provides an effective interface between action planning and task-compatible grasp selection.
\end{abstract}

\section{Introduction}
Service robots often grasp an object to enable a subsequent interaction such as handover, placement, pouring, carrying, or tool use. This introduces a \emph{temporal compatibility} requirement: a physically stable pickup can still be task-incompatible if the gripper occupies a functional region required next. For example, grasping a mug by its handle can obstruct a subsequent handover, and grasping scissors by the handle can leave the blade oriented toward the user.

Task-oriented grasping incorporates functional or semantic priors into geometric grasp selection \cite{tang2023graspgpt}\cite{tang2025foundationgrasp}\cite{li2024shapegrasp}, whereas language-conditioned manipulation specifies target interactions directly in text \cite{xu2024naturalvlm}\cite{nguyen2024language}. Multi-step manipulation provides an additional source of semantics: the ordered action plan. For a pickup action $a_k$, the immediate successor $a_{k+1}$ indicates what the robot must do next and therefore constrains the current grasp. Notably, $a_{k+1}$ is an executable task step rather than an explicit grasp-intent label; its verb, object, or destination encodes the upcoming interaction. For instance, \emph{GoTo(user)} implies that the pickup should preserve a handover-compatible region. We ask whether the local pair $(a_k,a_{k+1})$ can serve as a compact interface between high-level planning and task-oriented grasp selection.

\begin{figure}[t]
    \centering
    \includegraphics[width=\columnwidth]{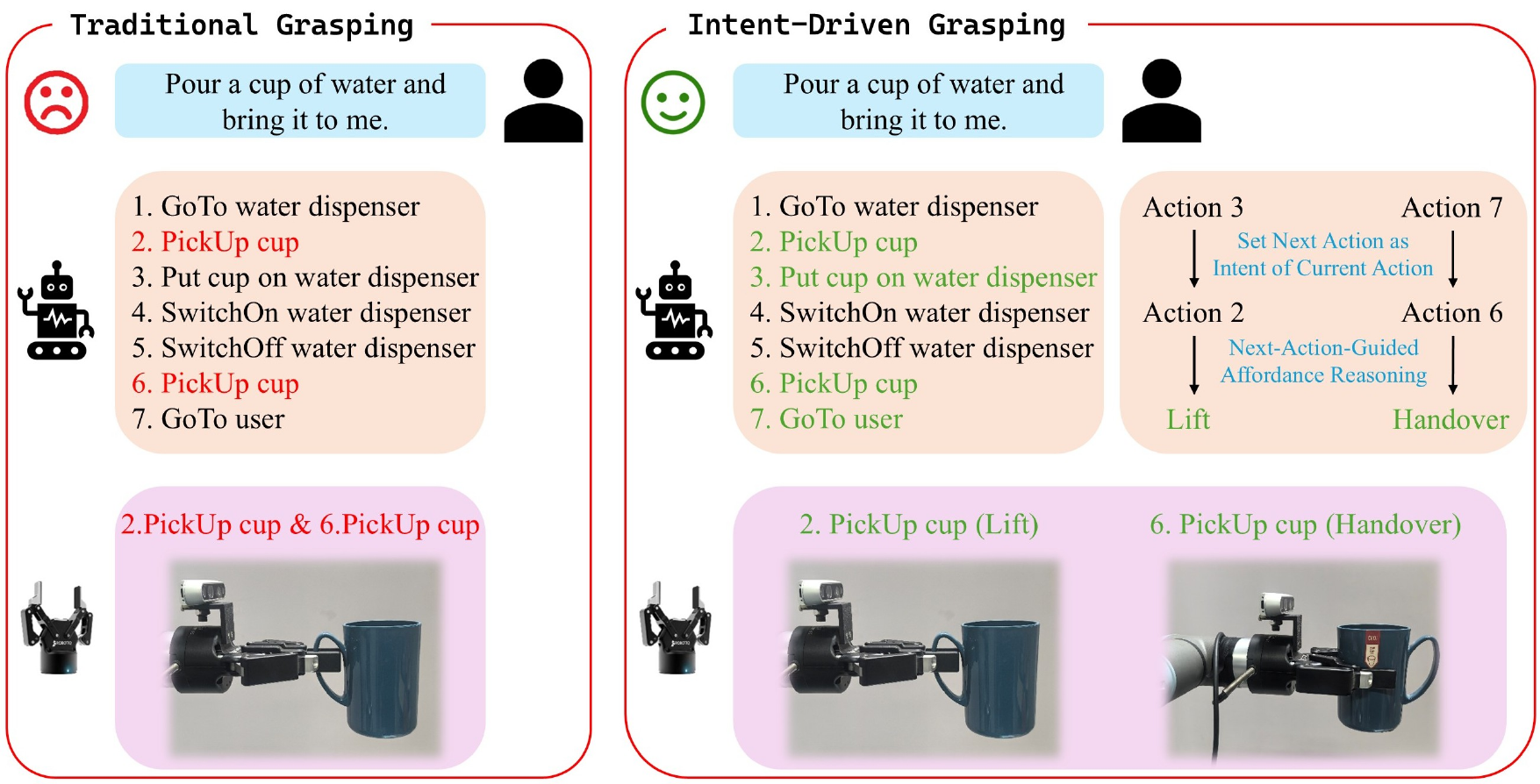}
    \caption{Motivating example for ``Pour a cup of water and bring it to me.'' Successor context distinguishes lift before dispenser placement from handover before delivery.}
    \label{fig:motivation}
\end{figure}

Figure~\ref{fig:motivation} illustrates two pickups of the same cup within one task. The first pickup is followed by placement at the water dispenser and requires a lift-oriented intent on the handle, whereas the second pickup is followed by navigating to the user and requires a handover-oriented intent on the body. Although the object is unchanged, the immediate future interaction alters the grasp requirement.

Addressing this problem involves two core challenges. First, the validity of $a_{k+1}$ depends on the local ordering of the generated plan, since an incorrectly ordered successor can impose an incompatible grasp condition. LLM-based task planning has been studied in ALFRED, VirtualHome, and LOTA-Bench \cite{shridhar2020alfred}\cite{puig2018virtualhome}\cite{choi2024lota}, while service-robot planners further integrate ontology knowledge, hierarchical scene graphs, and execution-aware reasoning \cite{li2024fine}\cite{li2026grhp}\cite{li2025semantically}\cite{wang2026temporal}. Second, because the action pair $(a_k,a_{k+1})$ specifies symbolic task transitions rather than object geometry, the reasoner must ground this action context in the visual observation of the target object.

We therefore propose \method. First, a LoRA-adapted LLM decomposes a high-level instruction into an ordered action sequence and extracts each pickup--successor pair. Second, a CLIP-based multimodal reasoner fuses the local action pair with the target RGB observation to infer a discrete grasp intent. Third, a fixed 6-DoF \executor synthesizes the 3D grasp pose from the target point cloud and predicted intent. Experiments across ALFRED and WAH-NL planning benchmarks, a 68-class grasp-intent dataset derived from InstructPart, the 3DAP pose benchmark, and real-world UR3 trials validate each stage of the pipeline. In particular, matched successor context achieves \accMatched\% intent accuracy, compared with \accCurrentOnly\% without the successor and \accShuffled\% with a shuffled successor.

\section{Related Work}
\subsection{Language-Based Task Planning}
ALFRED couples household instructions with action sequences in AI2-THOR \cite{shridhar2020alfred}, VirtualHome represents household activities as executable programs \cite{puig2018virtualhome}, and LOTA-Bench benchmarks language-oriented task planners \cite{choi2024lota}. Recent service-robot planners have combined LLMs with object ontology knowledge \cite{li2024fine}, graph-fused hierarchical planning \cite{li2026grhp}, LLM-supervised vision-language-action policies \cite{li2025semantically}, and temporal Bayesian search over dynamic 3D scene graphs \cite{wang2026temporal}.

Task context has also been used for reinforcement-learning-based multimodal object search \cite{li2025task}, while integrating graph topology with ontology supports household object relation inference \cite{li2024transformer}. Rather than focusing solely on plan generation or target search, \method investigates how the local action ordering following a pickup constrains grasp selection. Our planner combines LoRA fine-tuning with in-context demonstrations and structured prompting to enforce a deterministic action format \cite{wei2022chain}.

\subsection{Task-Oriented Grasping}
GraspGPT incorporates semantic knowledge from LLMs \cite{tang2023graspgpt}, FoundationGrasp leverages foundation models for open-vocabulary task-oriented grasping \cite{tang2025foundationgrasp}, and ShapeGrasp reasons over zero-shot geometric part decomposition \cite{li2024shapegrasp}. End-state comfort introduces post-pickup kinematic criteria \cite{maranci2024enabling}, while language-conditioned 3D methods map text descriptions to affordance regions and 6-DoF poses \cite{nguyen2024language}. Unlike methods conditioned on an isolated single-step command, \method infers the semantic grasp condition from the coupling between a pickup action and its planned successor prior to 3D pose synthesis.

\subsection{Reasoning About Future Interaction}
Downstream interaction constraints have been modeled via deep affordance foresight \cite{xu2021deep}, fine-grained natural language guidance \cite{xu2024naturalvlm}, and visual-textual chain-of-affordance reasoning in vision-language-action models \cite{li2025coa}. In addition, RAM retrieves and transfers affordance priors across objects \cite{kuang2024ram}, and Robo-ABC generalizes affordances via semantic correspondence \cite{ju2024robo}. Rather than predicting dense future states or long affordance chains, \method extracts the immediate successor from an executable symbolic plan as a compact local condition for grasp-intent inference.

\section{Method}
\begin{figure*}[t]
    \centering
    \includegraphics[width=0.9\textwidth]{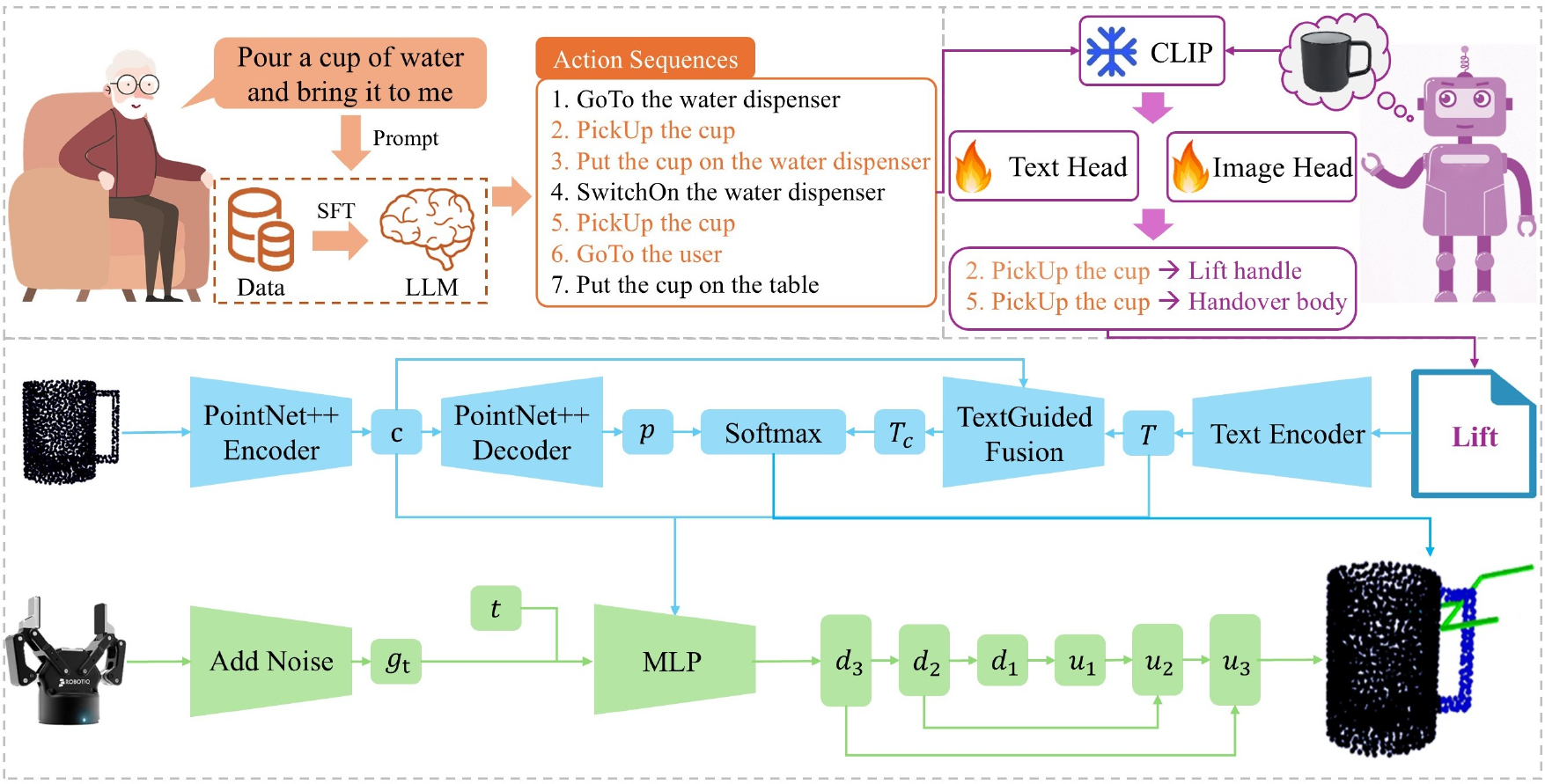}
    \caption{System architecture. The upper path assigns successor-conditioned intents to pickups. The fixed lower path fuses intent text with PointNet++ features and generates diffusion-based 6-DoF poses.}
    \label{fig:pipeline}
\end{figure*}

Figure~\ref{fig:pipeline} illustrates the \method architecture. The upper path converts a high-level instruction into an ordered action sequence and infers a discrete grasp intent from each pickup--successor pair and the target RGB image. The lower path realizes that intent as a 6-DoF grasp pose from the target point cloud via a fixed geometric backend, decoupling temporal task reasoning from 3D pose synthesis.

\subsection{Problem Definition}
Let $u$ denote a high-level task instruction, $I$ an RGB observation, and $X=\{x_i\}_{i=1}^{N}$ the target-object point cloud. We formulate the pipeline in Eqs.~\eqref{eq:plan}--\eqref{eq:grasp}:
\begin{align}
    \mathcal{A}&=P_{\theta}(u)=[a_1,a_2,\ldots,a_T] \label{eq:plan}\\
    c_k&=(a_k,a_{k+1}) \label{eq:pair}\\
    z_k&=R_{\psi}(I,c_k), \qquad z_k\in\mathcal{Z} \label{eq:intent}\\
    g_k&\sim G_{\phi}(X,z_k) \label{eq:grasp}
\end{align}
where $\mathcal{A}$ in Eq.~\eqref{eq:plan} is the $T$-step action sequence generated by planner $P_{\theta}$, $a_k$ is a pickup-type action, and $c_k$ in Eq.~\eqref{eq:pair} is its local action context paired with the immediate successor $a_{k+1}$. In Eq.~\eqref{eq:intent}, reasoner $R_{\psi}$ maps $I$ and $c_k$ to a discrete grasp intent $z_k$ within a finite functional vocabulary $\mathcal{Z}$, and executor $G_{\phi}$ in Eq.~\eqref{eq:grasp} samples a 6-DoF grasp pose $g_k$. Here, $a_{k+1}$ supplies contextual task evidence rather than equaling $z_k$. Using InstructPart \cite{wan2025instructpart} as the visual-part source, we construct a derived 68-class grasp-intent dataset covering service-relevant roles such as \emph{Handover}, \emph{Lift}, and \emph{Pour}. We use \emph{grasp intent} for the task-level role $z_k$ and \emph{affordance} for the geometric compatibility between object regions and that role. Equation~\eqref{eq:pair} forms the central abstraction: two pickups of the same object receive distinct semantic conditions whenever their immediate successors differ, conditioning each grasp on the next planned step rather than the entire future trajectory.

\subsection{Task-Sequence Planning}
We adapt LLaMA3-8B-Instruct \cite{grattafiori2024llama} to household task decomposition via LoRA-based supervised fine-tuning (SFT). Training pairs combine a high-level instruction with an executable action sequence from ALFRED/AI2-THOR and WAH-NL/VirtualHome. Given instruction $u$ and target action tokens $y_{1:M}$, the planner minimizes the negative log-likelihood objective in Eq.~\eqref{eq:nll}:
\begin{equation}
    \mathcal{L}_{\mathrm{plan}}
    =-\sum_{m=1}^{M}\log p_{\theta}(y_m\mid y_{<m},u)
    \label{eq:nll}
\end{equation}
with padding tokens masked out during loss computation. At inference, the structured prompt comprises six fields: \emph{Role}, \emph{Task}, \emph{Rule}, \emph{Example}, \emph{Input}, and \emph{Note}. Specifically, \emph{Rule} restricts generation to the environment action vocabulary, \emph{Example} specifies the decomposition format, and \emph{Note} enforces clean sequence output. This standardized format allows each pickup--successor pair $c_k$ in Eq.~\eqref{eq:pair} to be parsed deterministically from the predicted sequence.

The LLaMA3-8B training schedule uses a batch size of 2, gradient accumulation over eight steps, five epochs, a learning rate of $5\times10^{-5}$, a maximum sequence length of 1024, FP16 mixed precision, and gradient checkpointing, evaluating every 50 steps and saving checkpoints every 100 steps. For comparison, ChatGLM3-6B \cite{glm2024chatglm} is fine-tuned with a batch size of 4, 3000 steps, and a learning rate of $5\times10^{-5}$.

\subsection{Future-Action Intent Reasoning}
The intent reasoner builds on CLIP ViT-B/32. The visual encoder $E_v$ and text encoder $E_t$ followed by linear projections map $I$ and a textual rendering of $c_k$ into $D$-dimensional embeddings $\mathbf{z}_v,\mathbf{z}_t\in\mathbb{R}^{D}$. We then apply a cross-modal fusion block comprising multi-head attention ($\mathrm{MHA}$), residual layer normalization ($\mathrm{LN}$), and a fully connected ($\mathrm{FC}$) fusion layer, defined in Eqs.~\eqref{eq:clip}--\eqref{eq:fusion}:
\begin{align}
    \mathbf{z}_v&=\mathrm{Proj}_v(E_v(I)),\quad \mathbf{z}_t=\mathrm{Proj}_t(E_t(c_k)) \label{eq:clip}\\
    \mathbf{a}&=\mathrm{MHA}(\mathbf{z}_v,\mathbf{z}_t,\mathbf{z}_t) \label{eq:mha}\\
    \tilde{\mathbf{z}}_t&=\mathrm{LN}(\mathbf{z}_t+\mathbf{a}) \label{eq:ln}\\
    \mathbf{f}&=\mathrm{FC}([\mathbf{z}_v\Vert\tilde{\mathbf{z}}_t]) \label{eq:fusion}
\end{align}
Specifically, Eq.~\eqref{eq:clip} projects both modalities into a shared latent space. Equation~\eqref{eq:mha} computes the cross-modal attention update $\mathbf{a}$ using visual query $\mathbf{z}_v$ and textual key/value $\mathbf{z}_t$, and Eq.~\eqref{eq:ln} applies a residual connection and layer normalization to obtain the updated action-context embedding $\tilde{\mathbf{z}}_t$. In Eq.~\eqref{eq:fusion}, $\mathbf{z}_v$ and $\tilde{\mathbf{z}}_t$ are concatenated ($\Vert$) and projected through the fully connected fusion layer $\mathrm{FC}(\cdot)$ to produce the fused multimodal feature $\mathbf{f}$. A two-layer MLP classifier then maps $\mathbf{f}$ to the 68-class intent logits under the training objective in Eq.~\eqref{eq:intentloss}:
\begin{equation}
    \mathcal{L}_{\mathrm{intent}}=\mathcal{L}_{\mathrm{cls}}+0.5\mathcal{L}_{\mathrm{contra}}
    \label{eq:intentloss}
\end{equation}
which combines cross-entropy classification loss $\mathcal{L}_{\mathrm{cls}}$ and contrastive alignment loss $\mathcal{L}_{\mathrm{contra}}$.

Only the final two CLIP encoder layers, modality projection layers, fusion parameters, and contrastive temperature scale are fine-tuned. Training uses AdamW with a batch size of 32, a learning rate of $10^{-4}$, $224\times224$ image inputs, and a maximum text length of 77 tokens, outputting a discrete functional label $z_k$ via feature-level fusion.

\subsection{Downstream 6-DoF Pose Realization}
We adopt a fixed geometric backend, termed the Intent-Conditioned Pose Executor (\executor), to synthesize 3D grasps from the target point cloud $X$ and inferred intent text $z_k$. \executor employs a PointNet++ backbone for hierarchical point-cloud feature extraction \cite{qi2017pointnet++}, a frozen CLIP text encoder for the functional condition $z_k$, text-guided point-feature fusion, and conditional diffusion-based 6-DoF pose generation \cite{nguyen2024language}. All network parameters and grasp-ranking criteria in \executor remain frozen across our experiments, ensuring that successor context influences grasp selection strictly through the predicted intent $z_k$.

\section{Experiments}
\subsection{Protocol and Evaluation Logic}
All training and quantitative evaluations use two NVIDIA GeForce RTX 3090 GPUs and an Intel Core i9-9900X CPU under Ubuntu 18.04 with PyTorch. Task planning is evaluated on ALFRED and WAH-NL, and grasp-intent reasoning is evaluated on our 68-class InstructPart-derived dataset. Qualitative execution is examined in AI2-THOR and VirtualHome, while physical experiments use a UR3 robotic arm, an Intel RealSense D435i camera, and a Robotiq 2F-85 gripper.

The evaluation tests four components: (i) planning metrics and simulator traces assess the generated action sequences supplying $a_{k+1}$; (ii) controlled ablations with identical RGB inputs isolate the effect of $(a_k,a_{k+1})$ on intent prediction; (iii) the 3DAP benchmark evaluates the geometric pose quality of the fixed \executor backend; and (iv) real-robot trials test whether the resulting grasps leave the region required for the next interaction accessible.

\subsection{Task-Planning and Intent-Reasoning Results}
We first compare ChatGLM3-6B and LLaMA3-8B-Instruct before and after LoRA-based SFT, reporting task success rate (SR) on ALFRED and subgoal success rate (SSR) on WAH-NL. Table~\ref{tab:planning} lists the scores and absolute gains over each base model.

\begin{table}[t]
\centering
\caption{Task-planning results. Parentheses report absolute gains over the corresponding base model.}
\label{tab:planning}
\setlength{\tabcolsep}{3.0pt}
\renewcommand{\arraystretch}{0.95}
\begin{tabular*}{\columnwidth}{@{\extracolsep{\fill}}lcc@{}}
\toprule
Planner & ALFRED SR (\%) & WAH-NL SSR (\%) \\
\midrule
ChatGLM3 & 10.58 & 14.89 \\
ChatGLM3-SFT & 27.83 $(+17.25)$ & 19.06 $(+4.17)$ \\
LLaMA3 & 12.77 & 20.53 \\
LLaMA3-SFT & \textbf{35.26} $(+22.49)$ & \textbf{24.30} $(+3.77)$ \\
\bottomrule
\end{tabular*}
\end{table}

As shown in Table~\ref{tab:planning}, LoRA fine-tuning improves both models across both benchmarks. LLaMA3-SFT achieves absolute gains of 22.49 percentage points on ALFRED (35.26\% SR) and 3.77 percentage points on WAH-NL (24.30\% SSR), outperforming ChatGLM3-SFT on both datasets. We therefore use LLaMA3-SFT to generate ordered action sequences for the downstream pipeline. On the InstructPart-derived 68-class intent dataset, our multimodal reasoner reaches \accMatched\% accuracy versus 60.2\% for a zero-shot CLIP baseline. Table~\ref{tab:successor-ablation} further evaluates the impact of successor context under identical visual inputs.

\begin{table}[t]
\centering
\caption{Successor-context ablation on the InstructPart-derived 68-class grasp-intent dataset.}
\label{tab:successor-ablation}
\setlength{\tabcolsep}{3.2pt}
\renewcommand{\arraystretch}{0.98}
\begin{tabular*}{\columnwidth}{@{\extracolsep{\fill}}lcc@{}}
\toprule
Setting & Action context & Acc. (\%) \\
\midrule
Current only & $a_k$ & \accCurrentOnly \\
Shuffled successor & $(a_k,\tilde a_{k+1})$ & \accShuffled \\
Correct successor (ours) & $(a_k,a_{k+1})$ & \textbf{\accMatched} \\
\bottomrule
\end{tabular*}
\end{table}

In Table~\ref{tab:successor-ablation}, \emph{Current only} removes $a_{k+1}$, whereas \emph{Shuffled successor} replaces it with a mismatched action $\tilde{a}_{k+1}$ sampled from another task instance. All three variants share the exact same train/test split, RGB inputs, network architecture, optimization schedule, and 68-class vocabulary, varying only the action-context text. Conditioning on the matched pair $(a_k,a_{k+1})$ achieves \accMatched\% accuracy, outperforming \emph{Current only} by 6.9 percentage points and \emph{Shuffled successor} by 22.3 percentage points. Because the shuffled variant still provides a valid action string but breaks task correspondence, its performance drop below \emph{Current only} (\accShuffled\% vs.\ \accCurrentOnly\%) confirms that the gain arises from coherent temporal correspondence between $a_k$ and $a_{k+1}$ rather than merely adding a second action description.

\subsection{Execution of Generated Plans in Simulation}
\begin{figure}[t]
    \centering
    \includegraphics[width=\columnwidth]{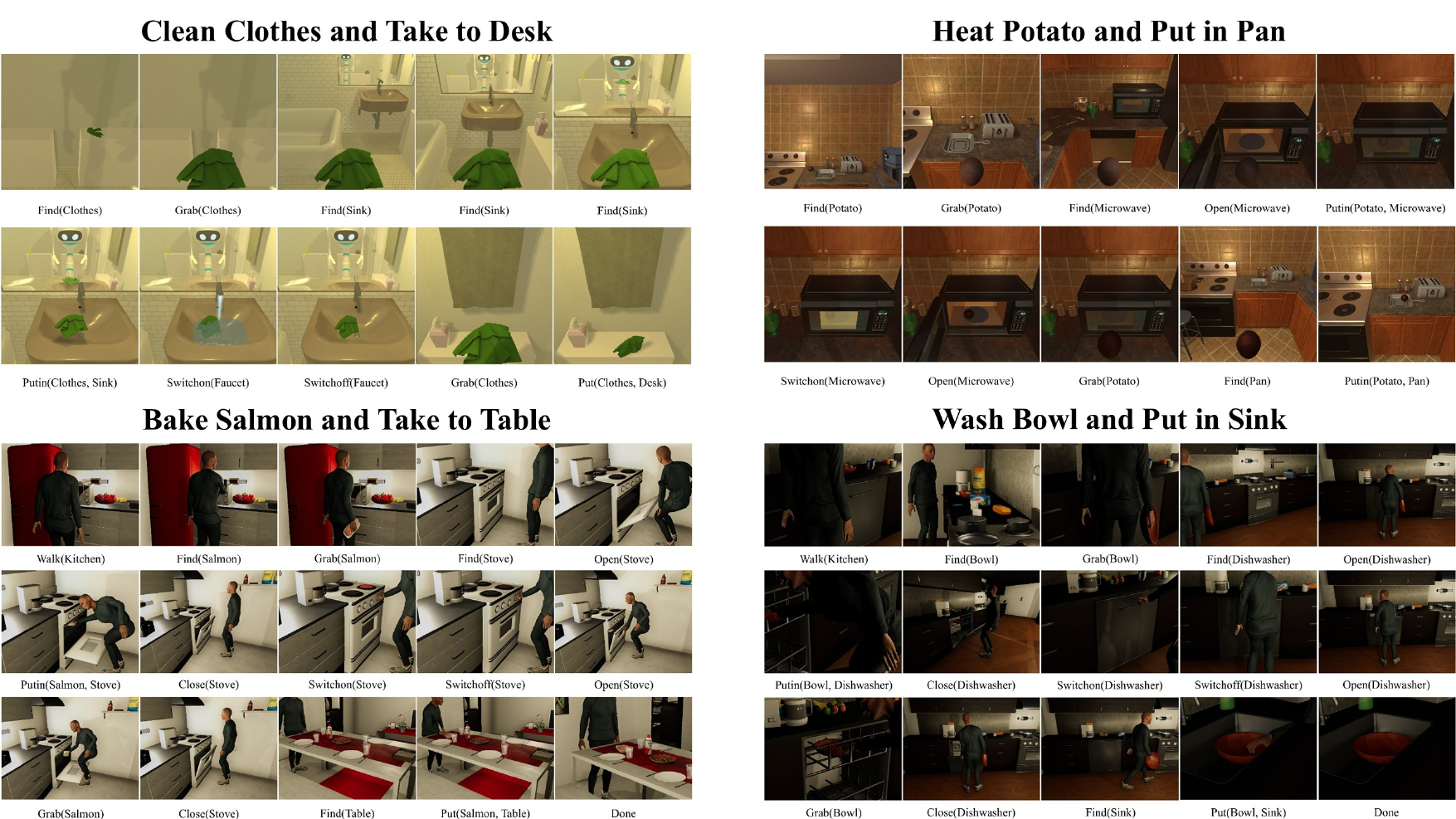}
    \caption{Execution traces for four generated plans in AI2-THOR (top) and VirtualHome (bottom), showing ordered interactions through completion.}
    \label{fig:sim}
\end{figure}

To illustrate how generated plans execute across multi-step tasks, Fig.~\ref{fig:sim} shows four representative execution traces: ``Clean Clothes and Take to Desk'' and ``Heat Potato and Put in Pan'' in AI2-THOR, and ``Bake Salmon and Take to Table'' and ``Wash Bowl and Put in Sink'' in VirtualHome.

The trajectories interleave navigation, pickup, placement, and appliance interactions rather than isolated pickups. Each sequence reaches its target terminal state, demonstrating how coherent action ordering provides reliable pickup--successor pairs $(a_k,a_{k+1})$ alongside the benchmark-wide planning results in Table~\ref{tab:planning}.

\subsection{Auxiliary 3D Grasp-Pose Evaluation}
To assess the geometric pose synthesis capability of the fixed \executor backend independently of upstream planning, we evaluate it under the 3DAP protocol \cite{nguyen2024language}. Here, mESM denotes the mean evaluated similarity metric (lower is better) and mCR denotes the mean coverage rate (higher is better), computed over 200 generated poses per object--affordance pair. Table~\ref{tab:pose} reports both metrics against 6-DoF grasping baselines.

\begin{table}[t]
\centering
\caption{Auxiliary 3D grasp-pose evaluation under the 3DAP protocol.}
\label{tab:pose}
\setlength{\tabcolsep}{5.0pt}
\renewcommand{\arraystretch}{0.95}
\begin{tabular*}{\columnwidth}{@{\extracolsep{\fill}}lcc@{}}
\toprule
Method & mESM $\downarrow$ & mCR (\%) $\uparrow$ \\
\midrule
6D-GraspNet \cite{mousavian20196} & 0.373 & 22.81 \\
6D-TGD \cite{chen2022learning} & 0.219 & 30.10 \\
3DAPNet \cite{nguyen2024language} & 0.120 & 44.63 \\
\executor (fixed) & \textbf{0.099} & \textbf{57.07} \\
\bottomrule
\end{tabular*}
\end{table}

Relative to 3DAPNet \cite{nguyen2024language}, the fixed \executor reduces mESM from 0.120 to 0.099 and improves mCR from 44.63\% to 57.07\%, while outperforming 6D-GraspNet \cite{mousavian20196} and 6D-TGD \cite{chen2022learning}. Together with Table~\ref{tab:successor-ablation}, these results verify that \executor reliably converts the inferred semantic intents into accurate 6-DoF grasp poses.

\subsection{Future-Action Compatibility on a Real Robot}
We next compare \method with FoundationGrasp \cite{tang2025foundationgrasp} in three physical UR3 manipulation tasks where the subsequent interaction imposes a functional requirement on the contact region: pot handover, scissors handover for tool use, and banana delivery for eating. Table~\ref{tab:robot} summarizes the post-grasp requirement for each task and compares whether the selected grasps leave the required region accessible.

\begin{table}[t]
\centering
\caption{Observed grasp compatibility in three robot cases (FG: FoundationGrasp).}
\label{tab:robot}
\footnotesize
\setlength{\tabcolsep}{2.0pt}
\renewcommand{\arraystretch}{0.96}
\begin{tabularx}{\columnwidth}{@{}>{\raggedright\arraybackslash}p{0.23\columnwidth}>{\raggedright\arraybackslash}X>{\centering\arraybackslash}p{0.10\columnwidth}>{\centering\arraybackslash}p{0.10\columnwidth}@{}}
\toprule
Task & Requirement after grasp & FG & Ours \\
\midrule
Pot handover & keep the handle accessible & \cmark & \cmark \\
Scissors handover & expose the handle to the user & \xmark & \cmark \\
Banana delivery & keep the edible body available & \xmark & \cmark \\
\bottomrule
\end{tabularx}
\end{table}

\begin{figure}[t]
    \centering
    \includegraphics[width=\columnwidth]{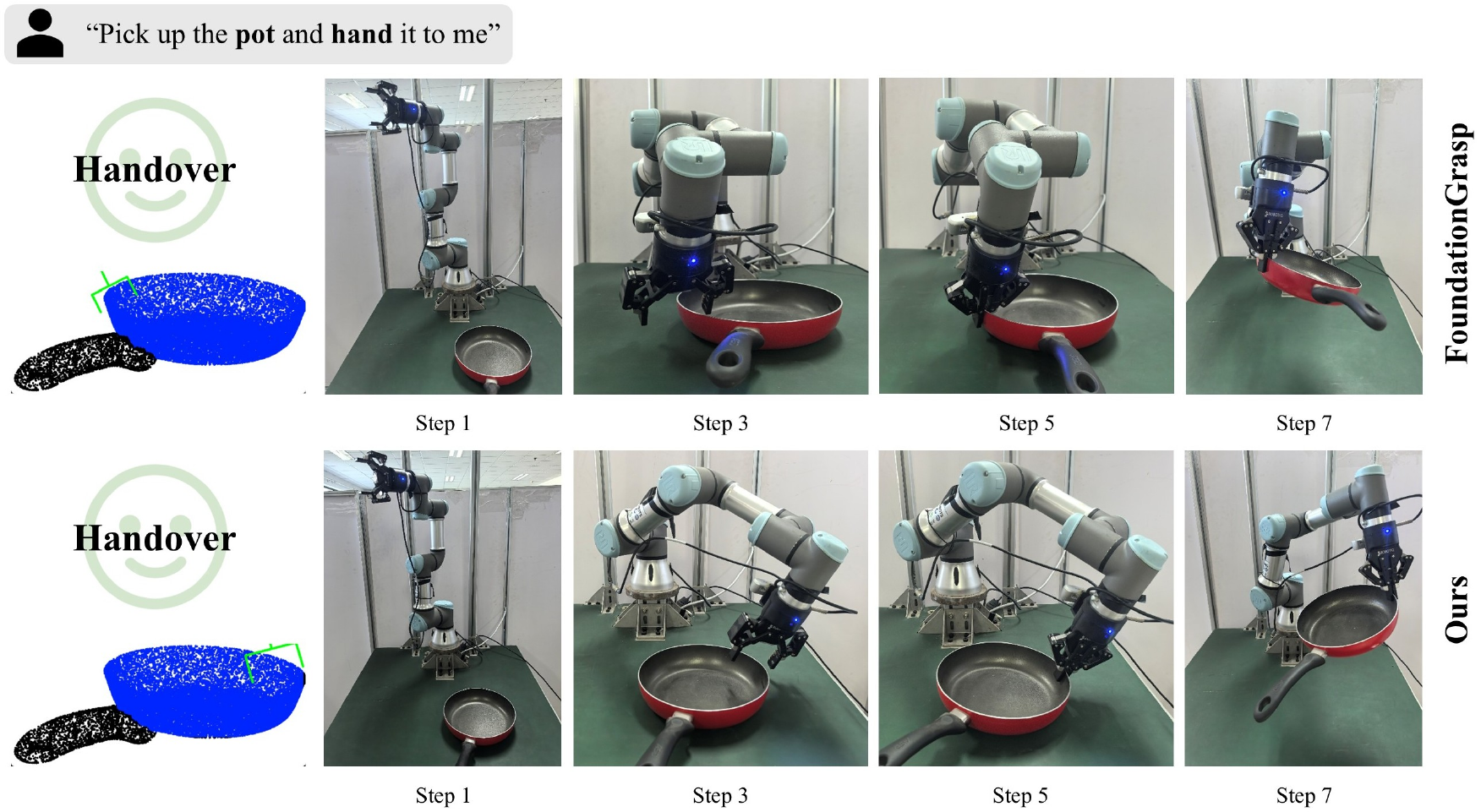}
    \caption{Pot-handover control. FoundationGrasp (top) and \method (bottom) both leave the handle accessible. Snapshots show Steps 1, 3, 5, and 7.}
    \label{fig:pot-comparison}
\end{figure}

\begin{figure}[t]
    \centering
    \includegraphics[width=\columnwidth]{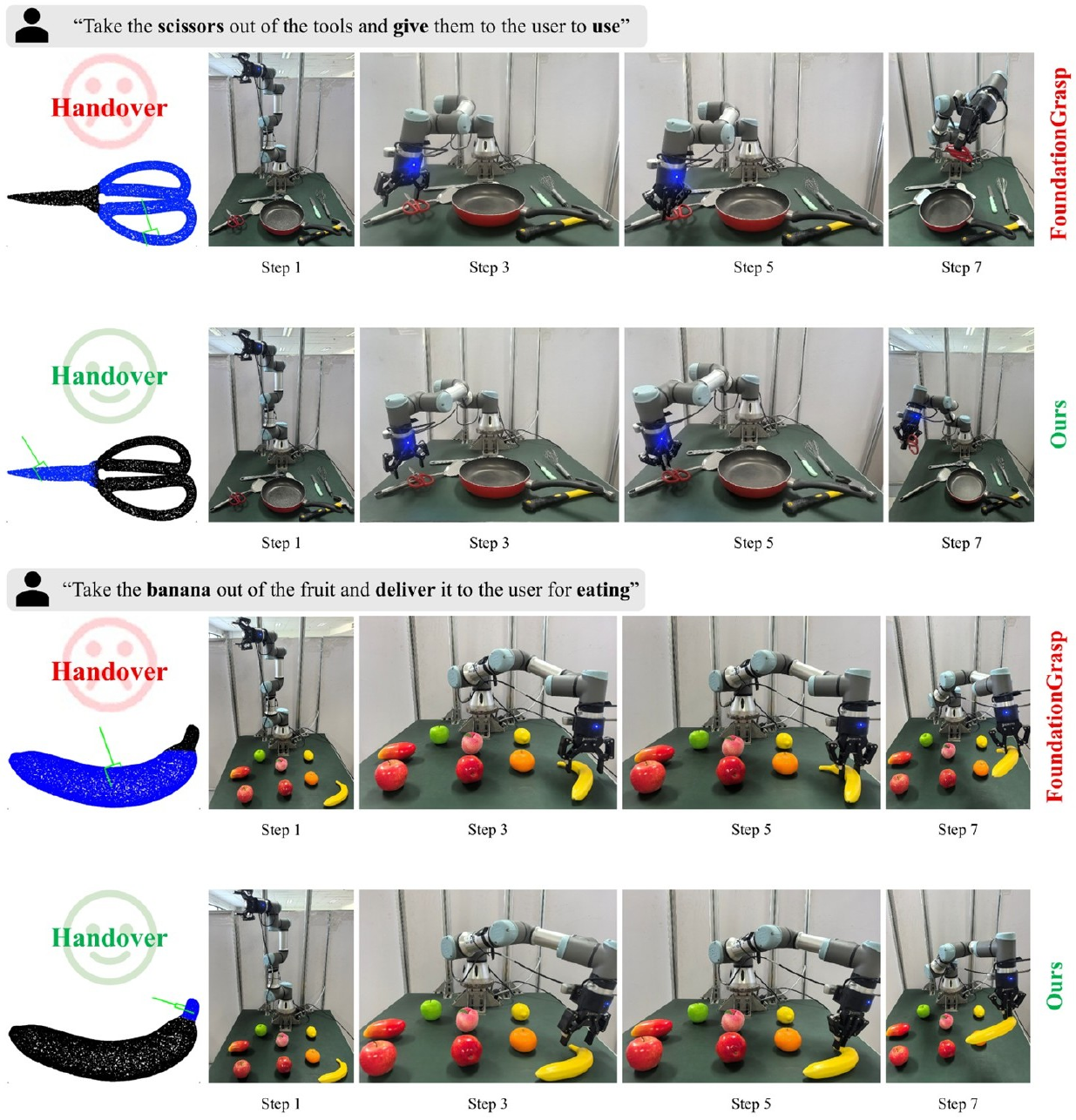}
    \caption{Diagnostic cases. Top: scissors handover, where \method leaves the handle available. Bottom: banana delivery, where \method leaves the edible body available. Each block shows the selected grasp and Steps 1, 3, 5, and 7.}
    \label{fig:scissors-banana-comparison}
\end{figure}

Figure~\ref{fig:pot-comparison} shows the pot-handover control case, where both FoundationGrasp and \method leave the pot handle accessible for reception. Figure~\ref{fig:scissors-banana-comparison} presents two diagnostic cases that separate the two methods. For scissors handover, FoundationGrasp grasps the handle directly and leaves the blade pointing toward the user, whereas \method shifts contact toward the closed blade region and leaves the handle available. For banana delivery, FoundationGrasp grasps across the central edible body, whereas \method grasps near the stem and leaves the body unobstructed.

As summarized in Table~\ref{tab:robot}, both methods preserve access to the pot handle, whereas only \method satisfies the post-grasp accessibility requirements in the scissors and banana tasks, demonstrating the practical benefit of successor-conditioned intent reasoning in real-world execution.

\subsection{Failure Analysis}
\begin{figure}[t]
    \centering
    \includegraphics[width=\columnwidth]{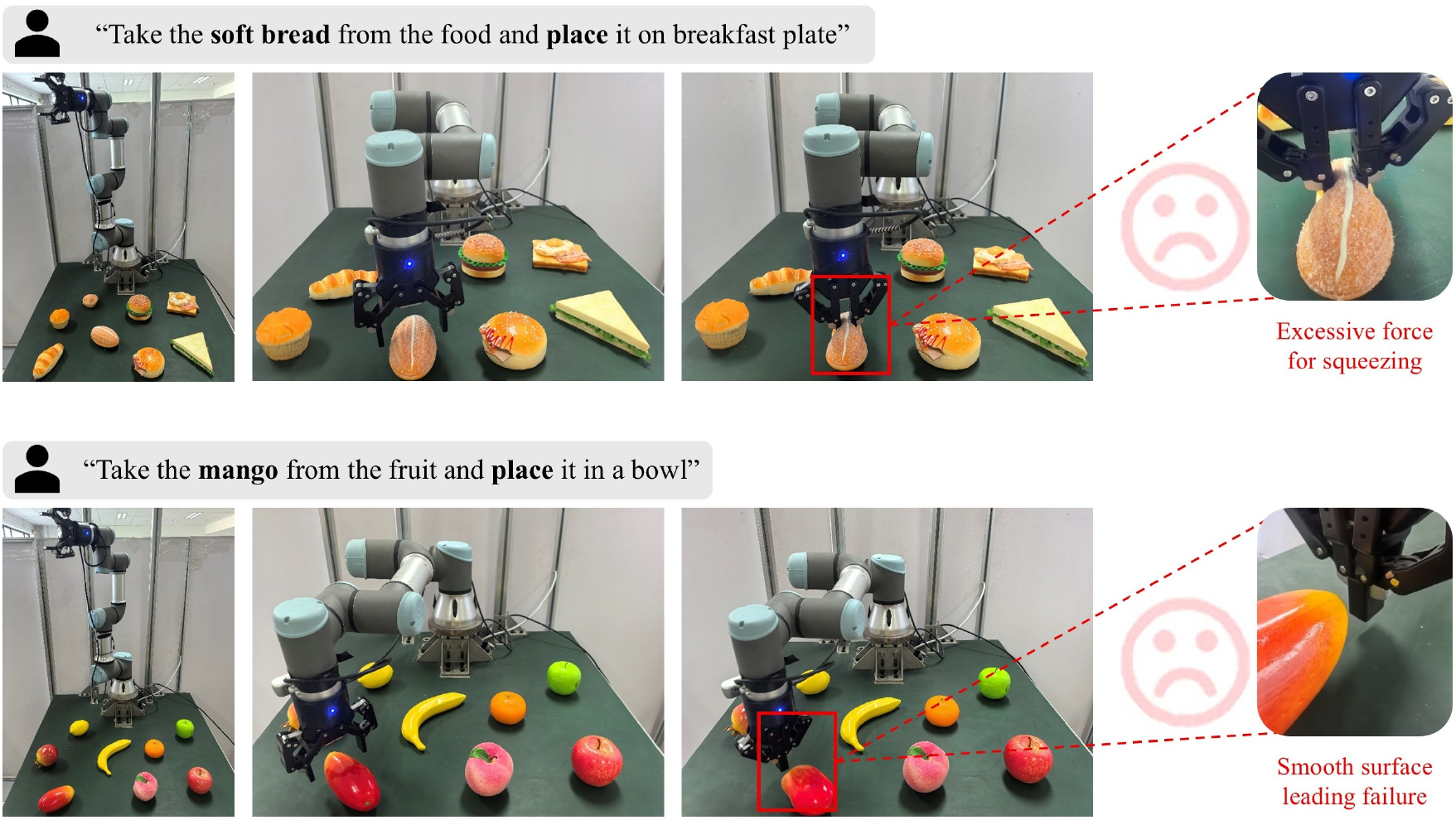}
    \caption{Physical failures after intent inference: bread deformation from fixed grip force and mango slip at a smooth, limited-area contact.}
    \label{fig:failure}
\end{figure}

Figure~\ref{fig:failure} illustrates two physical failure modes that separate high-level intent reasoning from low-level contact mechanics. In the bread placement task, the inferred intent aligns with placement, but the fixed closing force of the parallel-jaw gripper deforms the soft loaf due to the absence of tactile feedback. In the mango placement task, contacting the narrow curved end leads to slip because of the smooth surface and limited contact area.

These two cases distinguish functional intent selection from mechanical grasp stability: while the action pair $(a_k,a_{k+1})$ identifies an appropriate task-level role, reliable execution on compliant or low-friction objects additionally requires force regulation and friction-aware contact modeling.

\section{Discussion}
In multi-step manipulation, grasp suitability depends on the action following pickup, not only on lift stability. As shown in Fig.~\ref{fig:motivation}, two pickups of the same cup require different contact regions when followed by dispenser placement versus user handover. Table~\ref{tab:successor-ablation} confirms this: matched successor context raises intent accuracy from \accCurrentOnly\% to \accMatched\%, whereas a shuffled successor drops it to \accShuffled\%. Since the shuffled condition is still a valid action description, the gain stems from genuine temporal correspondence between $a_k$ and $a_{k+1}$, which the reasoner fuses with the RGB observation through Eqs.~\eqref{eq:clip}--\eqref{eq:fusion}.

Successor conditioning also provides a clean interface between symbolic planning and geometric manipulation. The pair $(a_k,a_{k+1})$ is extracted from the generated plan via Eq.~\eqref{eq:pair}, so its reliability depends on the LoRA-adapted planner (Table~\ref{tab:planning} and Fig.~\ref{fig:sim}); the inferred intent $z_k$ then conditions the fixed \executor (Table~\ref{tab:pose}) to synthesize 6-DoF poses from the point cloud. Real-robot results in Table~\ref{tab:robot} and Figs.~\ref{fig:pot-comparison} and~\ref{fig:scissors-banana-comparison} show that both methods preserve the pot handle, but only \method keeps the scissors handle exposed for safe handover and the banana body free for delivery. Limitations remain: the local pair uses a fixed two-step window and may miss longer-range dependencies, while the bread and mango failures in Fig.~\ref{fig:failure} show that semantic compatibility alone cannot ensure stable contact with deformable or slippery objects; future work should integrate tactile force regulation and contact-aware pose refinement.

\section{Conclusion}
This paper presented \method, a future-action-aware grasp intent reasoning framework that conditions multi-step service manipulation on the action immediately following each planned pickup. By fusing the local pickup--successor pair with the target RGB observation in a CLIP-based reasoner and passing the inferred discrete intent to a fixed 6-DoF pose executor, \method bridges symbolic task planning and task-compatible 3D grasp selection. Evaluations across ALFRED and WAH-NL planning benchmarks, our 68-class InstructPart-derived intent dataset, 3DAP pose synthesis, and physical UR3 demonstrations confirm that matched successor context significantly improves grasp-intent prediction and preserves access to task-critical functional regions during subsequent interactions.

\bibliographystyle{IEEEtran}
\bibliography{ref}

\end{document}